# $A^2$-VLA: Ambiguity-Awareness for Vision-Language-Action Policies

Matthew Lisondra, Beno Benhabib, *IEEE Member* and Goldie Nejat, *IEEE Member*

***Abstract*—Vision-Language-Action (VLA) policies allow for robot manipulation using natural-language instructions and visual observations. However, ambiguous instructions may not provide the needed task information, making multiple objects plausible as manipulation targets. In this paper, we introduce Ambiguity-Aware Vision-Language-Action ($A^2$-VLA), a zero-shot architecture for ambiguity-aware robot manipulation using frozen VLA policies. $A^2$-VLA is the first architecture to jointly address ambiguity in both the natural-language instruction and visual observation. The intended manipulation task and corresponding target object are first inferred and verified using Vision-Language-Model (VLM) scene understanding and open-vocabulary object detection. Visually competing object regions are then inpainted with local background estimates to provide a target-conditioned visual observation. For ambiguous multi-object instructions, sequential object-level subtasks are separated by detecting completion of the current subtask and re-evaluating the updated scene before selecting the next target object. Unlike most existing frameworks, $A^2$-VLA does not require task-specific VLA fine-tuning or additional user clarifications. Experiments in simulated single-arm robot and real-world bimanual robot-manipulation environments validate the higher Success Rates and Normalized Task Scores of $A^2$-VLA compared to state-of-the-art methods. An ablation study confirms the contributions of the main $A^2$-VLA architecture components. Our project page can be found at https://a2vla.github.io/.**

## I. INTRODUCTION

ROBOT manipulation is essential for tasks that require a robot to retrieve [1], sort [2], place [3], or hand over [4] objects. A user may specify a manipulation task using natural language instructions [5], [6]. However, these instructions may be ambiguous and not include the information needed to determine the intended task, making multiple objects plausible targets in a scene containing several objects.

The instruction ambiguity awareness problem requires inferring the intended task and identifying one or more corresponding target objects from incomplete instructions and the observed scene [7], [8]. It involves two related types of ambiguity: 1) ambiguous instruction interpretation, which occurs when the instruction does not contain enough information to identify the target object, required action, destination, or task sequence [7], [9]; and 2) visual perception ambiguity, which arises when several objects in the observed scene could satisfy the same instruction [10]-[12]. These ambiguity types are coupled, as an underspecified instruction increases the number of visually plausible target objects, while competing objects prevent the instruction from being uniquely associated with one object. Despite this coupling, existing approaches treat each ambiguity type separately.

This work was supported by the Natural Sciences and Engineering Research Council of Canada (NSERC), the Canada Research Chairs program, The Canadian Institute for Advanced Research (CIFAR) Innovation, Equity & the Future of Prosperity (IEP) program and the ADVENTOR NSERC CREATE fellowship. *Corresponding author: Matthew Lisondra.*

The authors are with the Autonomous Systems and Biomechatronics Laboratory (ASBLab), Department of Mechanical and Industrial Engineering, University of Toronto, Toronto, ON M5S 3G8, Canada (e-mail: matthew.lisondra@mail.utoronto.ca; beno.benhabib@utoronto.ca; goldie.nejat@utoronto.ca).

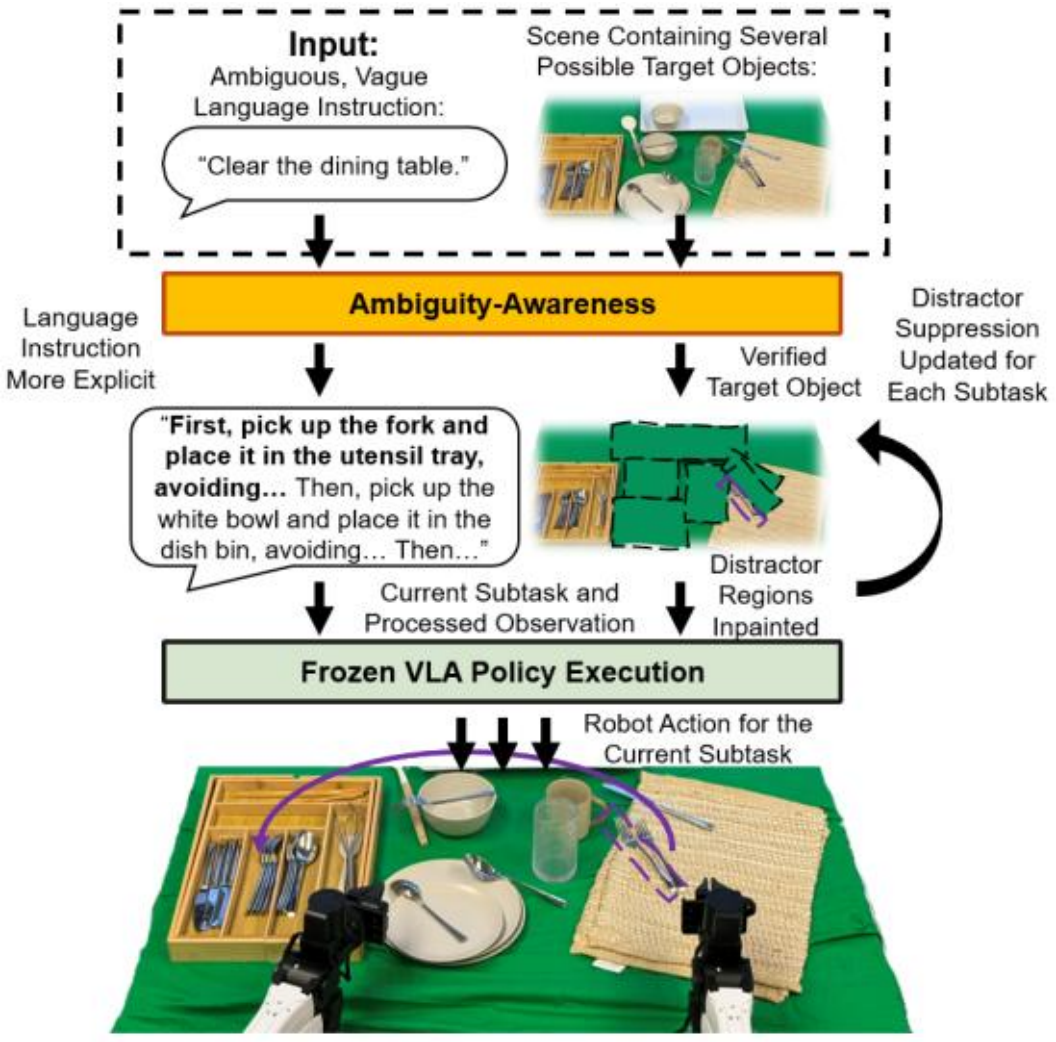

Fig. 1. Overview of $A^2$-VLA for an assistive dining-table-tidying task. $A^2$-VLA modifies a vague instruction into sequential manipulation subtasks and inpaints visual distractors before providing the modified instruction and observation to a frozen VLA for dual-manipulator execution.

Ambiguous instruction interpretation methods primarily address missing manipulation-task information [7]-[15], whereas visual perception methods primarily address how task-relevant information is represented in the robot’s visual input [8], [16]-[23].

Vision-Language-Action (VLA) policies can jointly condition robot actions on natural-language instructions and visual observations [24]-[26]. However, VLAs are typically trained using large robot-demonstration datasets in which the instructions explicitly describe the required manipulation task [27]-[29]. A frozen VLA preserves the pretrained visuomotor capabilities learned from these datasets without task-specific fine-tuning, but its fixed parameters cannot be updated to accommodate ambiguous deployment instructions that lack this level of task detail. Therefore, ambiguous instruction interpretation and visual perception ambiguity must be addressed together for frozen VLA policies. To the authors’ knowledge, no existing approach determines the intended manipulation task while also conditioning the visual observation toward its corresponding target object.

In this paper, we present the Ambiguity-Aware Vision-Language-Action ($A^2$-VLA) architecture for handling ambiguous natural-language robot manipulation instructions in scenarios containing multiple candidate target objects, Fig. 1. $A^2$-VLA uses the language instruction and the observed scene to determine the intended manipulation task and corresponding target object. It then provides the frozen VLA with a policy-compatible manipulation instruction and a target-conditioned visual observation. The main contributions of $A^2$-VLA are:

1) the first zero-shot joint language-and-vision ambiguity awareness architecture for robot manipulation tasks. The architecture uniquely utilizes frozen VLAs to jointly address missing manipulation-task information in both language instruction and visual context among multiple plausible target objects for individual inferred tasks.

2) the development of a novel Ambiguity-Aware Planner for ambiguous multi-object robot manipulation. The planner uniquely combines dual-model target verification using Vision-Language-Model (VLM) scene understanding and open-vocabulary object detection. Therefore, it provides target-conditioned visual inpainting of semantically competing object regions to localize to the intended task object.

## II. RELATED WORKS

We discuss prior work with respect to: 1) ambiguous instruction interpretation methods [7], [9]-[15], and 2) visual perception methods [8], [16]-[23].

### *A. Ambiguous Instruction Interpretation Methods*

Ambiguous instruction interpretation methods address missing or uncertain task information prior to robot manipulation. These methods include: 1) clarification and disambiguation methods [7], [9]-[13]; and 2) uncertainty-alignment methods [14], [15].

*1) Clarification and Disambiguation Methods:* These methods address ambiguity through user clarification [7], [9], [10], object attributes [11], or scene-based object-reference reasoning [13]. In [7], Ask-to-Clarify used visual observations and instructions to iteratively ask the user clarification questions and incorporate the user’s responses until the missing manipulation-task information was obtained. In [9], Classifying and Disambiguating User Commands for Reliable Interactive Robotic Agents (CLARA) used a Large Language Model (LLM) to classify high-level robot commands for tabletop pick-and-place and object-handover tasks as clear, ambiguous, or infeasible, and requested user clarification for ambiguous commands. In [10], AmbResVLM used a fine-tuned VLM to detect ambiguous instructions and generate clarification. Then SAM 2 generated the centers of the object segmentation masks and provided them to a Task Auto-Parameterized and Skill Segmented Gaussian Mixture Model (TAPAS-GMM) for robot execution. In [11], an attribute-guided partially observable Markov decision process selected attribute-based or pointing-based questions to disambiguate robot grasp targets. In [13], Transcrib3D used Modulated Detection for End-to-End Multi-Modal Understanding (MDETR) to build a textual representation of the 3D scene, from which GPT-4 selected the referenced object.

*2) Uncertainty-Alignment Methods:* These methods determine whether candidate high-level robot actions are sufficiently supported for execution [14], [15]. In [14], KnowNo used Pathways Language Model 2-Large (PaLM-2L) with conformal prediction, where PaLM-2L generated candidate high-level mobile-manipulator robot plans, such as picking up objects or placing objects into drawers and reformulated the selection among these candidate plans as multiple-choice question answering. In [15], the Large Language Models (LLMs) alongside Bayesian inference for uncertainty Alignment in robotic Planners (LBAP) used GPT-4 with Bayesian inference to update candidate-action probabilities using scene and world-knowledge, requesting clarification when no candidate object-manipulation action, such as object placement or retrieval was sufficiently supported.

### *B. Visual Perception Methods*

Visual perception methods modify, augment or condition the visual information used by a robot policy.

*1) Visual Prompting and Target-Conditioning Methods:* In [8], Marking Open-world Keypoint Affordances (MOKA) used GPT-4V to identify task-relevant keypoints and waypoints for robot grasp and motion planning. In [20], Manipulation of Open-World Objects (MOO) conditioned a Robotics-Transformer-1 (RT-1) policy on the target object localized by OWL-ViT. In [21], Two-stream Architecture Policy Model (TPM) used GPT-4 to infer a manipulator’s target object and tracked its location by a mask over time.

*2) Visual Robustness and Observation-Intervention Methods:* These methods modify observations during training or at runtime to reduce the effect of task-irrelevant regions. In [17], domain randomization trained an object-localization network on visually varied simulated scenes. The resulting object localization identified the object to be grasped by the robot manipulator, which was then used by the motion planner. In [18], Robot Learning with Semantically Imagined Experience (ROSIE) semantically augmented the image observations of robot trajectories to train RT-1, and in [19], Mask Distractions (MaDi) jointly trained a pixel-level masking network with a reinforcement learning policy. In [22], Bring-Your-Own VLA (BYOVLA) perturbed visual regions to identify those that affected the frozen VLA’s predicted manipulator pick-and-place actions. In [23], Robotic Policy Inference via Synthetic Observations (ROSO) used Stable Diffusion to change the appearance of out-of-distribution target objects in pick-and-place tasks toward the training distribution of a frozen CLIPort policy.

*3) Visual Observation-Augmentation Methods:* In [16], Visual-Trace Prompting VLA (TraceVLA) extracted point trajectories from previous visual observations and overlaid them on robot observations. These trajectories provided in-formation on previous manipulator and object movements during tasks. OpenVLA was fine-tuned using these augmented observations for robot manipulation.

### *C. Summary of Limitations*

Ambiguous instruction interpretation methods infer missing or uncertain manipulation-task information but do not inherently modify or condition the visual observation to reduce competition among multiple plausible target objects [7], [9]-[15]. Consequently, these methods address the language-side ambiguity without simultaneously reducing visual competition for a frozen VLA. As a result, a frozen VLA may receive a clarified manipulation instruction while the visual observation still contains multiple plausible targets, leaving visual competition among candidate target objects not addressed before execution.

Visual perception methods modify, condition, or augment robot observations but do not inherently infer missing manipulation-task information from an ambiguous instruction [8], [16]-[23]. Overall, existing visual perception methods do not jointly address missing manipulation-task information and visual competition among multiple plausible target objects for an unchanged frozen VLA. As a result, even when visual competition is reduced, a frozen VLA may still receive an underspecified instruction that does not provide the information needed to determine the intended manipulation task and corresponding target object before execution.

To address the above limitations, we propose $A^2$-VLA, a zero-shot architecture that jointly addresses missing manipulation-task information and visual competition among multiple plausible target objects for an unchanged frozen VLA. By inferring the missing manipulation-task information and reducing visual competition according to the same verified target, $A^2$-VLA provides the frozen VLA with consistent language and visual inputs without additional user clarification, task-specific VLA fine-tuning, or repeated VLA inference to estimate visual-region sensitivity.

## III. INSTRUCTION AMBIGUITY AWARENESS PROBLEM

The instruction ambiguity awareness problem considers a robot executing natural-language object-manipulation tasks in an environment, $\varepsilon$, containing multiple objects. We formulate the problem for $M \in \{1,2\}$ robot manipulators. At each timestep, $t$, the robot receives an observation, $o_t = (I_t^h, \{I_t^{w,i}, p_t^i\}_{i=1}^{M})$, where $I_t^h$ is a head-camera RGB image, and $I_t^{w,i}$ and $p_t^i$ are the wrist-camera RGB image and proprioceptive state of manipulator $i$. Given a user instruction, $u$, a frozen pre-trained VLA policy, $\pi_\theta$, executes an action $a_t = \pi_\theta(o_t, u)$, where $\theta$ denotes fixed policy parameters.

The goal of the current subtask is $g^* = (x^*, \eta^*, \lambda^*)$, where $x^*$ is the intended target object, $\eta^*$ is its intended location, and $\lambda^*$ denotes task constraints such as spatial relations or object attributes. Let $\mathcal{H}(u, o_0)$ denote the set of candidate task hypotheses $h = (x, \eta, \lambda)$ consistent with the instruction and initial observation. The instruction is ambiguous when $|\mathcal{H}(u, o_0)| > 1$.

Execution over a finite horizon, $T$, produces a trajectory $\tau = \{o_0, a_0, \ldots, o_T, a_T\}$. Let $S(\tau, g^*) \in \{0,1\}$ denote the task-success function, where $S(\tau, g^*) = 1$ if $\tau$ satisfies $g^*$. The objective is to construct a policy-compatible manipulation instruction, $z$, that specifies a single task hypothesis inferred from $u$ and $o_0$, including the target object, destination, and task constraints, and maximizes the expected task success of the frozen VLA:

$$z^* = \underset{z}{\operatorname{argmax}}\, \mathbb{E}(S(\tau(z), g^*) | u, o_0, \pi_\theta), \tag{1}$$

where $\tau(z)$ is the trajectory generated when the frozen VLA receives $z$, i.e., $a_t = \pi_\theta(o_t, z)$. Thus, $z$ must specify the missing manipulation-task information and a target object that is visually supported by the robot observation.

## IV. $A^2$-VLA ARCHITECTURE

The proposed $A^2$-VLA architecture consists of two main components, Fig. 2: 1) an *Ambiguity-Aware Planner* (*AAP*), which jointly addresses ambiguity in natural-language instructions and visual observations, and 2) a *Frozen VLA Policy*, which generates robot manipulation actions from the resulting explicit instruction and target-conditioned observation. Table I summarizes the nomenclature used in $A^2$-VLA.

### *A. Ambiguity-Aware Planner (AAP)*

The *AAP* consists of three modules: 1) the *Ambiguity Interpretation Module* (*AIM*), 2) the *Visual Distractor Inpainting Module* (*VDIM*), and 3) the *Subtask Isolation Module* (*SIM*).

#### *1) Ambiguity Interpretation Module (AIM)*

The *VLM-based instruction-interpretation* submodule provides $u$ and $o_0$ to a VLM conditioned on a fixed ambiguity-resolution prompt, $\rho$, which guides the VLM to infer a candidate manipulation task and target object from the observed scene. The VLM output at the initial timestep $t_0$ is:

$$R_0 = f_{\text{VLM}}(u, o_0, \rho) = \{L_q, x_q, b_q, K, D, B_D\}, \tag{2}$$

where $q \in \mathcal{H}(u, o_0)$ is the selected candidate task hypothesis; $L_q$ is the candidate policy-compatible instruction; $x_q$ is a visual description of the candidate target object; $b_q$ is its bounding box; $K$ is the VLM-generated inventory of visible objects; $D$ is the set of plausible alternative objects; and $B_D$ is the set of their bounding boxes.

TABLE I: NOMENCLATURE USED IN $A^2$-VLA

| | |
|---|---|
| $M$ | Number of robot manipulators |
| $o_t$, $\tilde{o}_t$ | Robot observation and target-conditioned observation |
| $I_t^h$, $I_t^{w,i}$ | Head-camera and wrist-camera RGB images |
| $p_t^i$ | Proprioceptive state of manipulator $i$ |
| $u$ | User natural-language instruction |
| $\pi_\theta$, $\theta$ | Frozen VLA policy and its fixed parameters |
| $a_t$ | Robot action prediction at timestep $t$ |
| $g^*$, $\mathcal{H}(u, o_0)$ | Goal state and set of candidate task hypotheses |
| $\rho$ | Ambiguity-resolution prompt |
| $L_q$, $x_q$, $b_q$ | Candidate instruction, target, and target bounding box |
| $K$ | VLM-generated inventory of visible objects |
| $D$, $B_D$ | Distractor objects and their bounding boxes |
| $\gamma_{\text{VLM}}$, $\gamma_{\text{OWL}}$ | Binary VLM and OWLv2 verification variables |
| $c_{\text{OWL}}$, $\tau_{\text{OWL}}$ | OWLv2 confidence score and detection threshold |
| $\chi$ | Target-verification decision |
| $L_c$, $L_0$ | Verified and distractor-augmented instructions |
| $\alpha$, $w_{bg}$ | Bounding-box padding fraction, background sampling width |
| $S_t$, $N$ | Portion of completed subtasks, total number of subtasks |
| $p_k^{\text{init}}$ | Initial proprioceptive state of subtask $k$ |
| $C_k$, $L_t$ | Completed-subtask instructions and current instruction |

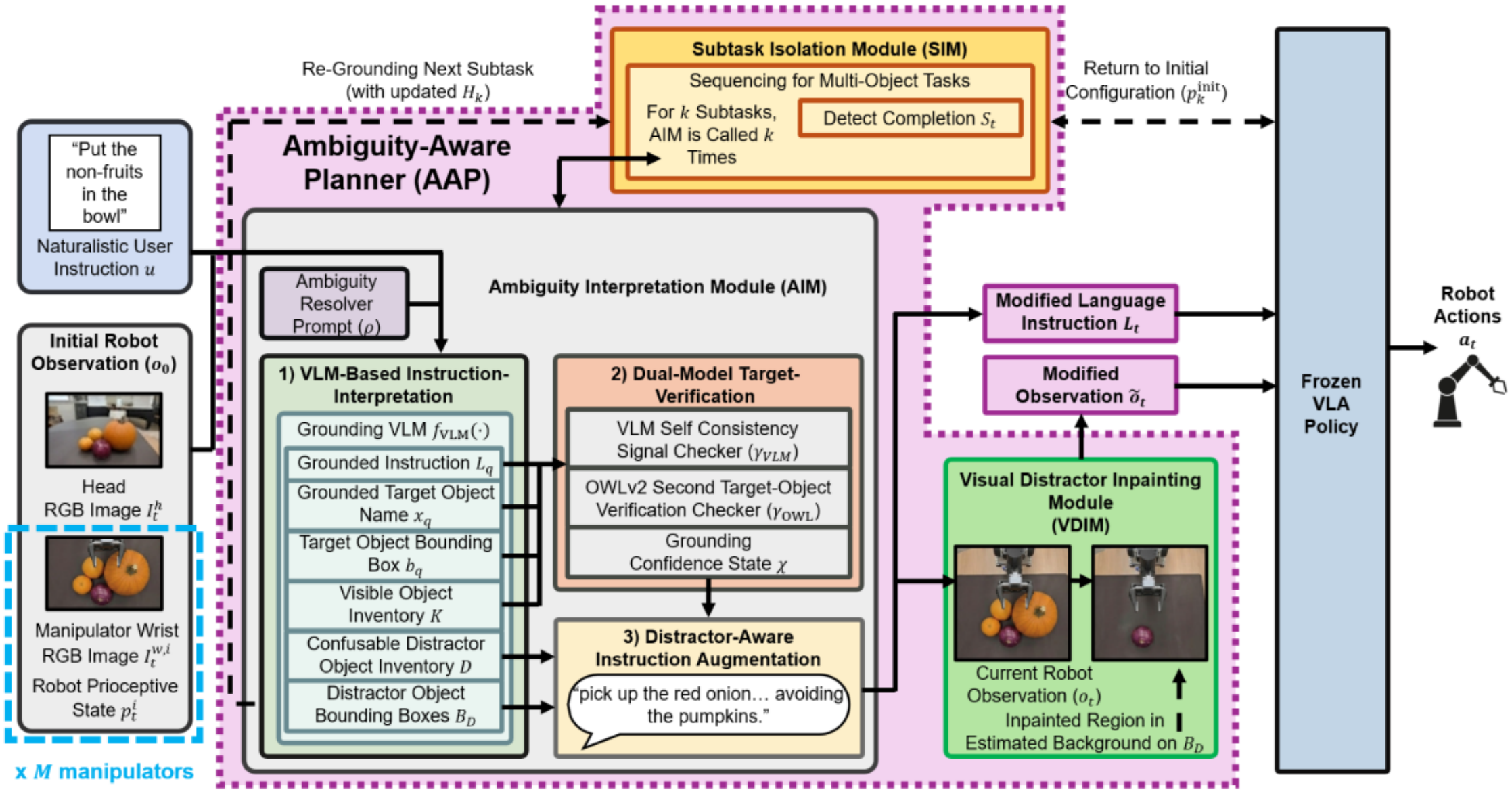

Fig. 2. Overview of the proposed $A^2$-VLA architecture. AIM infers and verifies the target, VDIM inpaints visual distractors, and SIM reinitiates ambiguity processing from the updated scene for multi-object tasks. The resulting instruction and observation are provided to the frozen VLA for action generation.

Within this single VLM call, the VLM lists in $K$ every distinct graspable object visible in $I_0^h$ as a short color-and-type description (e.g., “*red hammer*”). The VLM then compares each object in $K$ with the underspecified noun, attribute, category, or referent in $u$, and selects one target from the consistent objects, using visible color, size, or position cues in $I_0^h$ and $\{I_0^{w,i}\}_{i=1}^{M}$ when several objects match. $L_q$ is outputted as a concise action-verb command in the instruction format of the Distributed Robot Interaction Dataset (DROID) [28], and all remaining competing alternative objects are assigned to $D$.

The *dual-model target-verification* submodule evaluates whether the candidate target object is visually supported using two complementary checks: 1) a VLM scene-understanding check, and 2) a cross-model open-vocabulary object-detection check using OWLv2 [30].

The VLM scene-understanding check evaluates whether $x_q$ is identified within $K$, and whether the VLM provides a corresponding $b_q$. A binary variable, $\gamma_{\text{VLM}}$, is assigned a value of 1 when both conditions are satisfied and 0 otherwise:

$$\gamma_{\text{VLM}} = \begin{cases} 1, & \text{if } x_q \in K \text{ and } b_q \neq \emptyset \\ 0, & \text{otherwise} \end{cases}. \tag{3}$$

The cross-model check uses OWLv2 [30], which provides object detections with corresponding confidence scores. Given the initial robot head-camera RGB observation, $I_0^h$, and candidate target description, $x_q$, OWLv2 returns the maximum detection confidence:

$$c_{\text{OWL}} = f_{\text{OWL}}(I_0^h, x_q), \tag{4}$$

where $f_{\text{OWL}}$ denotes the OWLv2 detector and $c_{\text{OWL}} \in [0,1]$ is the maximum confidence assigned to an image region corresponding to $x_q$. A binary detection variable, $\gamma_{\text{OWL}}$, is assigned a value of 1 when this confidence satisfies the detection threshold, $\tau_{\text{OWL}}$, and 0 otherwise:

$$\gamma_{\text{OWL}} = \begin{cases} 1, & \text{if } c_{\text{OWL}} \geq \tau_{\text{OWL}} \\ 0, & \text{otherwise} \end{cases}. \tag{5}$$

$\tau_{OWL} = 0.20$ was determined through empirical calibration on preliminary simulated and real-world scene observations, as it separated visually present candidate target objects, with confidence scores of approximately 0.4 to 0.9, from absent objects, with scores of approximately 0.05 to 0.18.

The dual-model target verification decision, $\chi$, requires agreement between the VLM scene-understanding check and the OWLv2 detection check:

$$\chi = \gamma_{\text{VLM}} \wedge \gamma_{\text{OWL}}. \tag{6}$$

The policy-compatible instruction, $L_c$, is then selected as:

$$L_c = \begin{cases} L_q, & \text{if } \chi = 1, \\ u, & \text{if } \chi = 0. \end{cases} \tag{7}$$

Thus, if the candidate target object is supported by both checks, the instruction, $L_q$, is retained as $L_c$. The resulting instruction, $L_c$, is then provided to the *Distractor-Aware Instruction Augmentation* submodule together with the distractor set, $D$.

The *distractor-aware instruction-augmentation* submodule appends explicit non-target object information to the manipulation language instruction:

$$L_0 = \phi(L_c, D), \tag{8}$$

where $\phi(\cdot)$ is a text-composition function that appends an explicit exclusion clause to $L_c$ naming every distractor object, $d_k \in D$. Since $D$ contains only visible objects identified by the VLM as plausible alternatives to the accepted target for the same manipulation task, the appended clause explicitly indicates which competing objects should not be selected. If $D = \emptyset$, no exclusion clause is appended and $L_0 = L_c$. If $D \neq \emptyset$, $\phi(\cdot)$ concatenates $L_c$ with the phrase “*avoiding the…*” followed by the names of all distractor objects, $d_k \in D$, separated by “*or*”. For example, if $L_c$ is “*pick up the orange and place it in the bowl*” and $D = \{\text{pumpkin}, \text{red onion}\}$, then $L_0$ becomes “*pick up the orange and place it in the bowl, avoiding the pumpkin or red onion.*” The corresponding distractor bounding boxes, $B_D$ are then provided to the *VDIM*.

#### 2) *Visual Distractor Inpainting Module (VDIM)*

The *VDIM* receives $o_t = (I_t^h, \{I_t^{w,i}, p_t^i\}_{i=1}^M)$ and $B_D$ from the *AIM*, and inpaints the region of each distractor bounding box, $b_j \in B_D$, in the head-camera RGB image using local background estimates:

$$\tilde{I}_t^h = \psi(I_t^h, B_D; \alpha, w_{bg}), \tag{9}$$

where $\psi(\cdot)$ replaces the pixels of each padded bounding box with the median RGB value of the surrounding border pixels. The bounding-box padding fraction, $\alpha$, and local background sampling width, $w_{bg}$, were determined through empirical calibration on preliminary simulated and real-world experimental environments to provide coverage of VLM-predicted distractor regions while limiting replacement of surrounding task-relevant pixels. We set $\alpha = 0.12$ as the smallest value covering the predicted distractor region. The local background sampling width was set to $w_{bg} = 0.01 * \min(H, W)$.

The resulting target-conditioned robot observation is defined as:

$$\tilde{o}_t = \left(\tilde{I}_t^h, \{I_t^{w,i}, p_t^i\}_{i=1}^M\right). \tag{10}$$

$\tilde{o}_t$ and $L_0$ are then provided to the *Frozen VLA Policy*.

#### 3) *Subtask Isolation Module (SIM)*

The *SIM* executes a multi-object instruction as a sequence of isolated object-level subtasks, each subtask consists of a manipulation of one target object to its intended location. Let $S_t$ denote the portion of required subtasks completed at timestep $t$:

$$S_t = \frac{S_t^{\text{com}}}{N}, \tag{11}$$

where $N$ is the number of subtasks and $S_t^{\text{com}}$ is the number of subtasks whose target objects have been placed by timestep $t$. A subtask completion event is detected when:

$$\Delta S_t = S_t - S_{t-1} \geq \eta, \qquad S_t < 1 \tag{12}$$

where $\eta = 1/N$. After each completion event, the robot returns to the initial proprioceptive state of the completed subtask, $p_t \rightarrow p_k^{\text{init}}$, where $p_k^{\text{init}} = (q_k^{\text{init}}, r^{\text{init}})$ consists of the robot joint configurations at the beginning of subtask $k$, $q_k^{\text{init}}$, and the open-gripper state $r^{\text{init}}$, providing a consistent starting state for the next subtask. Pending actions of the preceding subtask are discarded, and the *AAP* is reinitiated with the updated observation. Let $C_k$ denote the instructions executed for the $k$ completed subtasks. The instruction interpretation for subtask $k + 1$ is:

$$R_{k+1} = f_{\text{VLM}}(u, o_t, \rho, C_k), \tag{13}$$

where $C_k$ excludes the targets of completed subtasks from the next target selection. The *AIM* and *VDIM* then produce $L_{k+1}$ and $\tilde{o}_t$, and the current instruction is updated as $L_t = L_{k+1}$.

### B. *Frozen VLA Policy*

The *Frozen VLA* Policy preserves the pretrained visuomotor capabilities of the VLA, as $A^2$-VLA does not modify $\theta$. The input provided to the policy at timestep $t$ is:

$$(L_t, \tilde{o}_t) = \left(L_t, \tilde{I}_t^h, \{I_t^{w,i}, p_t^i\}_{i=1}^M\right). \tag{14}$$

For $M$ manipulators, $\{I_t^{w,i}, p_t^i\}_{i=1}^M$ contains the wrist-camera observation and proprioceptive state for each manipulator $i$. For single-object tasks, $L_t = L_0$.

At each timestep $t$, the frozen VLA policy generates a robot action prediction, $a_t$:

$$a_t = \{a_t^i\}_{i=1}^M = \pi_\theta(\tilde{o}_t, L_t). \tag{15}$$

The action prediction for each manipulator, $a_t^i$, is a single control action or an action chunk, depending on the action horizon of the frozen VLA. The final output of the *Frozen VLA Policy* is the set of robot action predictions, $\{a_t^i\}_{i=1}^M$, each sent to its $i$-th manipulator's low-level joint and gripper controllers.

## V. EXPERIMENTS

We conducted: 1) a comparison study with SOTA methods in a high-fidelity robot-manipulation simulator, 2) an ablation study of the $A^2$-VLA design choices, and 3) real-world experiments on a physical bimanual system.

For the experimental implementation of $A^2$-VLA, GPT-6 [31] was used as the VLM for the *AAP* as it has achieved the highest performance on multimodal reasoning and visual-understanding benchmarks [32], [33]. The parameters $\tau_{\text{OWL}} = 0.20$ and $\alpha = 0.12$ were kept constant between tasks. All methods were run on a workstation with an NVIDIA RTX 4090 GPU, an Intel Core i9-13900KF CPU and 32GB RAM.

### A. *SOTA Comparison Study*

The comparison study was conducted using RoboLab-120 [34]. We evaluated all 120 tasks and analyzed Success Rate (SR) and Normalized Task Score (NTS) performance by task difficulty: 64 simple, 39 moderate, and 17 complex tasks, and across visual, relational, and procedural competency groups of 84, 42, and 34 tasks, respectively. All methods used the “*vague*” instruction variant of RoboLab-120, since reduced instruction specificity decreases policy performance and is therefore suited to evaluating ambiguity awareness [7], [8]. Representative tasks are shown in Fig. 3.

SR [34], [35] is the percentage of episodes in which the complete intended task goal was achieved, and NTS [34] represents progress toward the intended task goal, with a fully completed task receiving an NTS of 1.

#### 1) *SOTA Comparison Methods*

We compared $A^2$-VLA against two SOTA frozen VLA baselines, $\pi_{0.5}$ [36] and GR00T N1.7 [37], and two SOTA ambiguity-handling methods, AmbResVLM [10] and BYOVLA [22]. $A^2$-VLA, AmbResVLM and BYOVLA used the same frozen $\pi_{0.5}$ policy, which achieved higher SR and NTS than GR00T N1.7, Table II.

**a) $\boldsymbol{\pi_{0.5}}$** [36]**:** $\pi_{0.5}$ is a VLA policy that jointly encodes visual observations, natural-language instructions, and robot proprioceptive state, and uses a flow-matching action expert to generate continuous robot action chunks for manipulation. It was selected as it is the highest performing open-source VLA policy on vague language-conditioned manipulation benchmark [34].

**b) GR00T N1.7** [37]**:** GR00T N1.7 is a VLA policy that uses a dual-system architecture in which a multimodal reasoning backbone provides task and scene representations to a diffusion-transformer action model for embodiment-specific ro-bot control. It was included as it is the second highest-ranked open-source VLA model family on the manipulation benchmark [34].

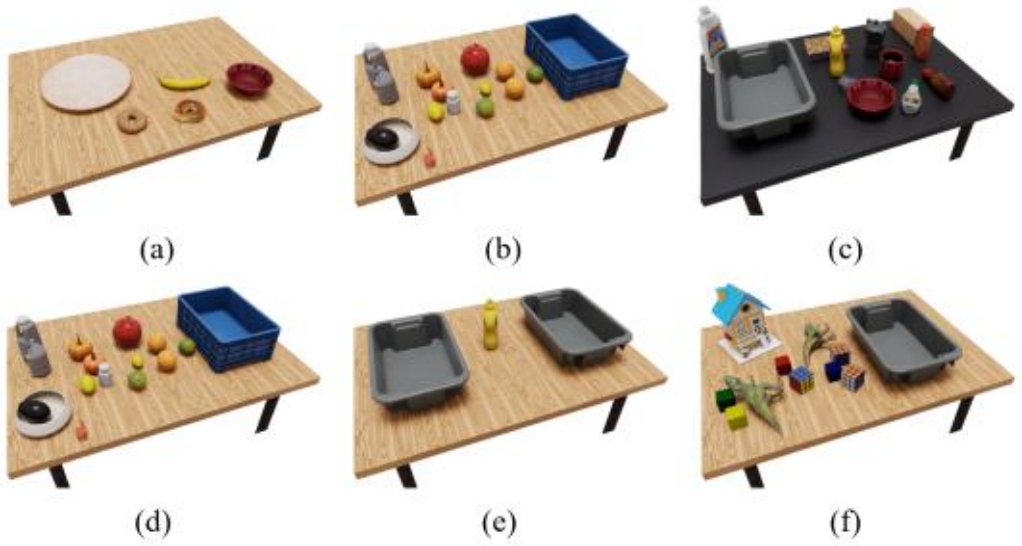

Fig. 3. Representative RoboLab-120 manipulation tasks evaluated using vague natural-language instructions: (a) simple, “*Put the fruit on the dish*”; (b) moderate, “*Clean up all the bottles*”; (c) complex, “*Put the sauces away*”; (d) visual, “*Put the bigger pumpkin away*”; (e) relational, “*Put the mustard in the left bin*”; and (f) procedural, “*Put blocks away.*”

**c) AmbResVLM** [10]**:** AmbResVLM is a language-side ambiguity-resolution method that uses a fine-tuned Molmo-7B-D-0924 VLM to detect ambiguous manipulation instructions and asks for clarification for only the initial object, for which the “*specific*” RoboLab-120 instruction was provided as the response. It was selected because it reasons directly from RGB scene observations, unlike KnowNo, which requires ground-truth object information [10].

**d) BYOVLA** [22]**:** BYOVLA is a runtime visual observation-intervention method that uses GPT-4o [38] with few-shot prompting to identify image regions that are irrelevant to the manipulation task. Grounded-SAM2 [39] then generates pixel-level segmentation masks for these identified regions. Regions whose perturbation measurably changes the predicted robot actions are inpainted. BYOVLA was selected as it addresses VLA sensitivity to visual distractors at runtime without fine-tuning.

### *2) Results*

Table II presents the overall performance comparison. A Friedman test found a statistically significant difference among the five methods for both SR ($\chi^2(4) = 392.034, p < 0.001$) and NTS ($\chi^2(4) = 416.780, p < 0.001$). Post-hoc two-sided Wilcoxon signed-rank tests with Holm correction found statistically higher SR and NTS for $A^2$-VLA than all four comparison methods ($p_{\text{Holm}} < 0.001$).

Table III presents performance across task-difficulty levels, where $A^2$-VLA achieved the highest SR and NTS at every level. Simple tasks mostly required manipulation of only one or two target objects. $A^2$-VLA identified and verified the intended target through *AIM* and inpainted the corresponding visually confusable distractor regions through *VDIM*, addressing the majority of target selection uncertainty arising from the ambiguous instruction and visual scene before action execution. In contrast, AmbResVLM retained competing objects in the visual observation, while BYOVLA modified the visual observation without determining which object the instruction referred to. Moderate tasks involved more objects and visual distractors than simple tasks. AmbResVLM’s Molmo-7B-D-0924 VLM modified the ambiguous instruction only to consider the target object from the initial observation at the start of each trial; before the first $\pi_{0.5}$ robot action was generated. With more competing distractors present in moderate tasks, the initial target interpretation can be incorrect, namely, AmbResVLM directed the same frozen $\pi_{0.5}$ policy toward the wrong object; whereas the unmodified $\pi_{0.5}$ policy retained the original ambiguous instruction and was not constrained by that incorrect target specification. The VLM was not called again after the initial completed subtask to identify the next target object (if different than the initial target object) from the updated scene. BYOVLA reduced interference from the additional distractors by modifying visually influential regions, but did not determine the intended target from the instruction. Therefore, when the instruction did not explicitly identify the target object, the task-irrelevant regions were not conditioned on this object. BYOVLA determined which proposed regions were affected by perturbing each region and measuring the resulting change in the generated actions, but did not directly determine the user intended object which resulted in task-irrelevant regions being selected based on their influence on the VLA actions rather than their relevance to the intended target. $A^2$-VLA first identified the target object with *AIM* and then used *VDIM* to inpaint distractors relative to that target.

TABLE II: COMPARISON OF $A^2$-VLA WITH SOTA BASELINE METHODS ON THE ROBOLAB-120

| Method | SR ↑ | NTS ↑ |
| --- | --- | --- |
| $\pi_{0.5}$ | 15.20% | 0.281 |
| GR00T N1.7 | 5.40% | 0.140 |
| AmbResVLM | 19.20% | 0.360 |
| BYOVLA | 20.00% | 0.324 |
| **$A^2$-VLA** | **41.70%** | **0.578** |

Complex tasks required more sequential object-level subtasks than simple and moderate tasks, with the scene changing after each completed manipulation. $A^2$-VLA’s *SIM* addresses this by detecting completion of each object-level subtask and not selecting the same subtask again during task completion. Furthermore, it reinitiates *AAP* using the updated scene before selecting the next target. AmbResVLM does not maintain completed-target information so a previously manipulated object can remain in the task instruction and be selected again instead of the next required object. BYOVLA modifies visually influential regions without isolating completed subtasks so its visual intervention does not identify which object manipulation has already been completed or which object is the next target.

Friedman tests found statistically significant differences among the five methods on simple tasks for SR ($\chi^2(4) =$

TABLE III: PERFORMANCE OF $A^2$-VLA WITH SOTA BASELINE METHODS ACROSS ROBOLAB-120 TASK-DIFFICULTY LEVELS

| Method | Simple | | Moderate | | Complex | |
| --- | --- | --- | --- | --- | --- | --- |
| | SR ↑ | NTS ↑ | SR ↑ | NTS ↑ | SR ↑ | NTS ↑ |
| $\pi_{0.5}$ | 16.2% | 0.244 | 17.9% | 0.376 | 5.3% | 0.203 |
| GR00T N1.7 | 7.2% | 0.099 | 4.9% | 0.228 | 0.0% | 0.060 |
| AmbResVLM | 26.6% | 0.344 | 12.8% | 0.367 | 5.9% | 0.338 |
| BYOVLA | 21.9% | 0.289 | 20.5% | 0.389 | 11.8% | 0.303 |
| **$A^2$-VLA** | **54.7%** | **0.641** | **28.2%** | **0.453** | **23.5%** | **0.629** |

TABLE IV: PERFORMANCE OF $A^2$-VLA WITH SOTA BASELINE METHODS ACROSS ROBOLAB-120 COMPETENCY AXES

| Method | Visual | | Relational | | Procedural | |
| --- | --- | --- | --- | --- | --- | --- |
| | SR ↑ | NTS ↑ | SR ↑ | NTS ↑ | SR ↑ | NTS ↑ |
| $\pi_{0.5}$ | 12.3% | 0.250 | 24.0% | 0.388 | 10.9% | 0.306 |
| GR00T N1.7 | 5.0% | 0.151 | 10.0% | 0.232 | 2.7% | 0.111 |
| AmbResVLM | 14.3% | 0.318 | 31.0% | 0.484 | 2.9% | 0.301 |
| BYOVLA | 15.5% | 0.276 | 33.3% | 0.433 | 8.8% | 0.295 |
| **$A^2$-VLA** | **35.7%** | **0.569** | **42.9%** | **0.500** | **23.5%** | **0.471** |

$239.920$, $p < 0.001$) and NTS ($\chi^2(4) = 240.062$, $p < 0.001$), on moderate tasks for SR ($\chi^2(4) = 139.547$, $p < 0.001$) and NTS ($\chi^2(4) = 121.108$, $p < 0.001$), and on complex tasks for SR ($\chi^2(4) = 57.456$, $p < 0.001$) and NTS ($\chi^2(4) = 63.859, p < 0.001$). Post-hoc two-sided Wilcoxon signed-rank tests with Holm correction found higher SR and NTS for $A^2$-VLA than all four comparison methods at each difficulty level ($p_{\text{Holm}} < 0.001$).

Table IV presents performance across the competency axes, where $A^2$-VLA achieved the highest SR and NTS on all three axes. Visual tasks required identifying the target by its visual attributes among distractors with similar color, size, or semantic appearance. $A^2$-VLA’s *AIM* verified the intended target using its visual attributes and *VDIM* inpainted these distractors, whereas AmbResVLM left the competing objects in the visual observation, and BYOVLA selected regions based on their influence on the VLA action prediction rather than their similarity to the verified target.

Relational tasks contained several plausible target objects, of which only one satisfied the relation stated in the instruction. $A^2$-VLA’s *AIM* used spatial and semantic relations in the instruction and scene to identify the intended target, while *VDIM* maintained consistency with that target in the visual observation. AmbResVLM could request clarification of the relation, but the frozen VLA still received all candidate objects in the visual observation, and BYOVLA did not determine which candidate object satisfied the relation.

Procedural tasks required sequential object-level subtasks in which completing each subtask changed which remaining object should be manipulated next. $A^2$-VLA provided the frozen VLA with a modified instruction and an inpainted visual observation specific to the target object of each subtask. AmbResVLM’s modified instruction specified the initial target object but did not modify ambiguous instructions for the remaining objects to be manipulated, resulting in lower SR and NTS than the unmodified $\pi_{0.5}$ method. For example, the ambiguous instruction provided to $\pi_{0.5}$ described the overall task goal of all target objects (e.g. “*put all the blocks away.*”) rather than specifying only the initial target object which AmbResVLM does (e.g. “*put the blue cube in the grey bin.*”). BYOVLA inpainted objects that were irrelevant to the initial subtask but are required for subsequent subtasks. This resulted in lower SR and NTS than the unmodified $\pi_{0.5}$. $\pi_{0.5}$ retained all objects in the visual observation throughout the overall task execution, thus, objects required for subsequent subtasks remained visible. These results show that just modifying the ambiguous instructions or removing objects required for subsequent subtasks can lower both SR and NTS.

Friedman tests found statistically significant differences among the five methods on the competency axes: namely, on visual tasks for SR ($\chi^2(4) = 283.178$, $p < 0.001$) and NTS ($\chi^2(4) = 299.905$, $p < 0.001$); relational tasks for SR ($\chi^2(4) = 133.259$, $p < 0.001$) and NTS ($\chi^2(4) = 103.238$, $p < 0.001$); and on procedural tasks for SR ($\chi^2(4) = 122.414$, $p < 0.001$) and NTS ($\chi^2(4) = 114.353$, $p < 0.001$). Post-hoc two-sided Wilcoxon signed-rank tests with Holm correction found higher SR and NTS for $A^2$-VLA than all four comparison methods on all three competency axes ($p_{\text{Holm}} < 0.001$).

TABLE V: ABLATION STUDY OF THE $A^2$-VLA ARCHITECTURE

| Variant | SR ↑ | NTS ↑ |
|---|---|---|
| $A^2$-VLA (w/ *AIM*) | 27.50% | 0.430 |
| $A^2$-VLA (w/ *VDIM*) | 31.70% | 0.474 |
| $A^2$-VLA (w/ *AIM + VDIM*) | 33.30% | 0.479 |
| **$A^2$-VLA** | **41.70%** | **0.578** |

## *B. Ablation Study*

**1) $A^2$-VLA with (w/) *AIM:*** without *VDIM* or *SIM*. This variant assessed the contribution of *AIM* addressing instruction ambiguity by identifying and verifying the intended target and explicitly identifying distractor objects, while leaving the visual observation unchanged.

**2) $A^2$-VLA w/ *VDIM:*** without *AIM* or *SIM*. This variant evaluated the contribution of *VDIM* reducing visual ambiguity by inpainting distractor objects while leaving the language instruction unmodified.

**3) $A^2$-VLA w/ *AIM + VDIM:*** without *SIM*. This variant evaluated the lone joint contribution of language-and-vision of *AAP*; without *SIM* here, the *AAP* was not reinitiated after a subtask was completed, so subsequent target selection did not use the updated scene state each time.

Table V presents the ablation results, where the higher performance of $A^2$-VLA w/ *AIM + VDIM* than $A^2$-VLA w/ *AIM* indicates that visually competing objects affected the frozen VLA’s action predictions even when the intended target was identified in the language input. The complete $A^2$-VLA achieved the highest performance, as *SIM* reinitiated *AAP* on the updated scene before the next subtask; this is different than with just *AIM + VDIM* whose non-updating understanding caused worse performance.

## *C. Real-World Experiments*

Real-world experiments used two 6-degrees of freedom (DoF) i2RT YAM robot manipulators and three RGB cameras, one on the robot’s head and one on each wrist, Fig. 4. AmbResVLM [10] and BYOVLA [22] were the real-world baselines, and all methods used the same frozen VLA policy $\pi_{0.5}$ [36].

We evaluated three manipulation tasks, each in a cluttered scene containing multiple visual distractor objects: 1) banana passing, “*I’m hungry! Can you place the banana on my right in the bowl (user’s view)?*”; 2) toy storage, “*Please help me put the two stuffed plush animal toys in the bin!*”; and 3) cup packing, “*I need placing all these cups in the bin, but can you start with either the yellow cup or blue cup?*” Each method was evaluated for 10 trials per task with results in Table VI.

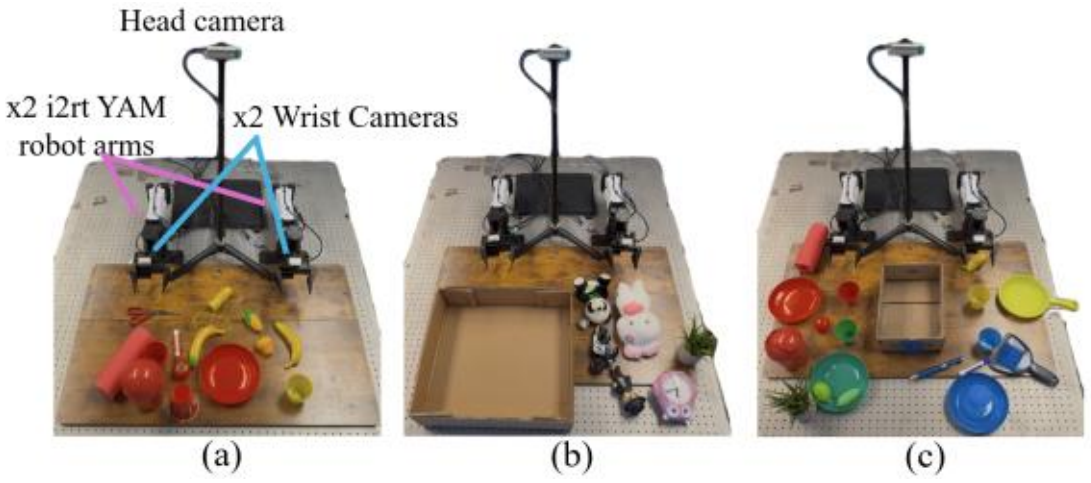

Fig. 4. Representative real-world experiments with the bimanual YAM robot setup, and three tasks: (a) banana passing, (b) toy storage, and (c) cup packing tasks.

TABLE VI: PERFORMANCE OF $A^2$-VLA ON REAL-WORLD EXPERIMENTS

| Method | Banana-Passing Task | | Toy-Storage Task | | Cup-Packing Task | |
|---|---|---|---|---|---|---|
| | SR ↑ | NTS ↑ | SR ↑ | NTS ↑ | SR ↑ | NTS ↑ |
| AmbResVLM | 10.0% | 0.150 | 30.0% | 0.350 | 20.0% | 0.260 |
| BYOVLA | 10.0% | 0.150 | 30.0% | 0.400 | 20.0% | 0.280 |
| **$A^2$-VLA** | **60.0%** | **0.700** | **80.0%** | **0.850** | **60.0%** | **0.670** |

For banana passing, $A^2$-VLA’s *AIM* used the cue “*the banana on my right*” to identify the intended banana based on its position in the scene, while *VDIM* reduced visual competition from the surrounding yellow cups and fruit. AmbResVLM picked up the yellow cup as it left the yellow distractors in the observation, and BYOVLA picked up a red pool noodle shaped like the banana as it inpainted regions based on their influence on the VLA action prediction.

For toy storage, $A^2$-VLA’s *SIM* reinitiated *AAP* after the first toy placement, allowing the remaining toy to be selected. AmbResVLM did not track that the first subtask was finished and continued generating actions toward the already placed toy, while BYOVLA did not complete the first placement as it did not determine which plush toy should be manipulated.

For cup packing, $A^2$-VLA’s *AIM* interpreted the initial ordering constraint, *VDIM* reduced visual competition from similarly colored objects, and *SIM* reinitiated *AAP* after each cup placement. AmbResVLM and BYOVLA both violated the ordering constraint by selecting the green cup first; BYOVLA modified the visual observation without interpreting which cup should be manipulated first.

Across the 30 paired real-world trials, a Friedman test found statistically significant differences among the three methods for both SR ($\chi^2(2) = 20.632$, $p < 0.001$) and NTS ($\chi^2(2) = 25.342$, $p < 0.001$). Post-hoc two-sided Wilcoxon signed-rank tests with Holm correction found statistically higher SR and NTS for $A^2$-VLA than both baselines ($p_{\mathrm{Holm}} < 0.001$).

## VI. Conclusion

In this paper, we presented $A^2$-VLA, a novel zero-shot architecture for ambiguity-aware robot manipulation using frozen VLA policies, which jointly addresses missing manipulation-task information in natural-language instructions and visually similar objects among multiple plausible target objects. $A^2$-VLA does not require task-specific VLA fine-tuning or user clarifications. Extensive experiments validated the higher success rate and normalized task score of $A^2$-VLA over SOTA baselines. Future work will extend $A^2$-VLA to incorporate explicit execution-failure detection and recovery.

## Acknowledgment

The authors would like to thank the following members of the ASBLab at UofT for their assistance with the experimental setup and the video and photo demonstrations: Haitong Wang, Souren Pashangpour, Glenn Takashi Shimoda, Yaseen Mohammad Rehman and Sujith Santharuban.